\documentclass[letterpaper, 10 pt, conference]{ieeeconf}
\IEEEoverridecommandlockouts
\usepackage[utf8]{inputenc}
\usepackage[T1]{fontenc}
\usepackage{times}
\usepackage{amsmath,amssymb,amsfonts}
\usepackage{graphicx}
\usepackage{booktabs}
\usepackage{multirow}
\usepackage[dvipsnames]{xcolor}
\usepackage{url}
\usepackage{tikz}
\usetikzlibrary{arrows.meta,positioning,fit,calc}
\usepackage[bookmarks=false, hidelinks]{hyperref}
\usepackage{cleveref}

\crefname{equation}{Eq.}{Eqs.}
\crefname{figure}{Fig.}{Figs.}
\crefname{table}{Table}{Tables}
\crefname{section}{Sec.}{Secs.}
\newcommand{\algline}[2]{\makebox[1.2em][r]{\scriptsize #1}\hspace{0.6em}#2\\}

\newcommand{\pct}[1]{#1\%}

\begin{document}

\title{\LARGE \bf Learning to Catch a Rocket Booster with Residual Reinforcement Learning}

\author{Tanay Kumar$^{1}$ and Priyank Dubey$^{1}$%
\thanks{$^{1}$Department of Aerospace Engineering, Texas A\&M University, College Station, TX 77843, USA. {\tt\small ktanay@tamu.edu}, {\tt\small priyank\_dubey@tamu.edu}}}

\maketitle
\thispagestyle{empty}
\pagestyle{empty}

\begin{abstract}
Tower-based booster recovery requires two machines to meet at one point in space and time: the vehicle must null its position, velocity and attitude errors at the catch height, and the catcher arms must be at the right azimuth and reach when it arrives. Unlike a catch tower with fixed arms, our tower's arms rotate about the vertical axis and extend radially, both under slow rate limits, so the catcher can move to meet the booster. We study this as a single continuous-control problem in which one policy commands both the booster (throttle, two gimbal angles and roll torque) and the rotating, extending arms. A catch is declared only if seven conditions hold at the instant the booster crosses the catch plane, so the terminal reward is sparse and conjunctive. We use model-free reinforcement learning throughout. In a MuJoCo implementation of this task, proximal policy optimization (PPO) trained from scratch never catches the booster, and at a 50\,Hz decision rate PPO does not improve on a policy cloned from a cascaded controller. Holding each action of a residual policy on top of that controller for five simulator steps (10\,Hz decisions) is the change that makes PPO improve: residual PPO reaches \pct{65.2}\,$\pm$\,3.2 over four seeds and \pct{72.5} for the best policy, against \pct{57.9} for the controller alone. A controller-fade analysis shows that the learned residual supplies 33--53\% of the control effort. All results are in a noise-free simulator.
\end{abstract}

\noindent\textbf{Code:} \href{https://github.com/ktanay05/autonomous-booster-catch}{\textcolor{blue}{github.com/ktanay05/autonomous-booster-catch}}

\section{Introduction}

Reusable launch vehicles are now recovered routinely by propulsive landing. Tower-based recovery replaces the landing legs with a pair of arms on the launch tower that close around the vehicle as it descends into position; the first such catch of an orbital-class booster took place in October 2024 \cite{space2024flight5}. The appeal is mass savings and faster turnaround. The difficulty is coordination: the booster and the catcher must arrive at the same point at the same time, with low relative speed and small tilt.

Existing approaches each cover only part of this problem. Convex-optimization guidance computes fuel-optimal descent trajectories to a fixed target \cite{acikmese2007convex,szmuk2017successive}. Deep reinforcement learning (DRL) has learned six-degree-of-freedom powered-descent and first-stage landing policies \cite{gaudet2018deep,iafrate2025propulsive}, but these also land on a fixed pad. Landing on a moving platform \cite{rodriguez2018deep} has a relative terminal condition, but the agent does not control the platform. Robotic catching \cite{zhang2024catchit} has an actuated catcher, but the object is passive. In tower catching both sides are actuated and both must be controlled together.

In this paper we pose tower catching as one control problem. A single policy outputs six continuous commands: throttle, two gimbal angles and roll torque for the booster, and yaw rate and extension rate for the catcher arms. The arms are slow (up to 9\,s for a $180^\circ$ swing), so the catch azimuth must be chosen early in the descent, while the booster pays for every lateral correction with propellant. A catch succeeds only if vertical speed, lateral speed, radial error, azimuth error, tilt, angular rate and grip closure are all within tolerance at the plane crossing.

\textit{Why a rotating catcher?} Current catch towers do not rotate in azimuth: their arms open, close and move vertically \cite{space2024flight5}. With fixed arms the catch point is a single spot, so the booster must remove any azimuth miss on its own, paying in propellant and tilt. Arms that rotate and extend turn the catch point into an annulus and let the catcher share the closing error with the booster. The two actuators have opposite costs: arm motion is cheap but slow, while booster maneuvering is fast but burns propellant. A fixed tower is the special case with zero arm rates, so studying the general case loses nothing. We treat rotation as a design option to evaluate, not as a description of existing hardware. In our setting it is essential: on the same 1000 start states, the cascaded controller catches \pct{57.9} with moving arms and none with the arms locked (\cref{sec:locked}).

We use model-free reinforcement learning: the policy is learned from simulated episodes alone, without learning or using a model of the dynamics. We find that standard PPO \cite{schulman2017ppo}, a model-free policy-gradient method, does not solve this task. Trained from scratch, it never produces a catch. Warm-started from a cloned controller at 50\,Hz, it degrades the starting policy instead of improving it. Our diagnosis is credit assignment over about 1400 decisions per descent. Two changes together make learning work: a residual policy \cite{silver2018residual,johannink2019residual} that keeps a cascaded controller in the loop, and a lower decision rate, in which each residual action is held for five simulator steps while the controller itself still runs at 50\,Hz.

Our contributions are:
\begin{itemize}
\item A MuJoCo benchmark for joint control of a booster and a catch tower whose arms rotate and extend, with a seven-clause conjunctive catch condition evaluated at an interpolated plane crossing, bounded potential-based shaping, and a blended curriculum (\cref{sec:problem}).
\item An empirical study showing that PPO fails on this task in its standard form: it does not learn from scratch, and at 50\,Hz every warm-started variant we tested stays at or below its starting point (\cref{sec:results}).
\item Evidence that lowering the decision rate of a residual policy to 10\,Hz makes PPO improve reliably: every seed beats the controller, giving \pct{65.2}\,$\pm$\,3.2 over four seeds and \pct{72.5} at best, against \pct{57.9} for the controller (\cref{sec:results}).
\item A controller-fade protocol and a control-share metric that measure how much of the control the learned residual actually provides (\cref{sec:fade}).
\end{itemize}

\section{Related Work}
\label{sec:related}

\textit{Powered-descent guidance:} Lossless convexification turns the non-convex thrust bound of a throttleable engine into a convex program that can be solved on board \cite{acikmese2007convex}, and successive convexification extends this to six-degree-of-freedom dynamics \cite{szmuk2017successive}. These methods give strong guarantees for landing at a fixed point. These methods have not been applied to a target that is itself actuated.

\textit{DRL for rocket landing:} Gaudet et al.\ trained six-degree-of-freedom powered-descent policies with PPO \cite{gaudet2018deep}. More recently, Iafrate et al.\ used PPO for integrated six-degree-of-freedom guidance and control of a launcher first stage with fuel-optimal shaped rewards \cite{iafrate2025propulsive}, and Chowdhury and Joshi used a three-stage curriculum with critic warm-up to land a rocket from far range \cite{chowdhury2026curriculum}. Like our work, both rely on PPO with reward shaping or a curriculum, but all of these control a single vehicle toward a fixed pad. To our knowledge, no prior work learns a joint policy for a descending vehicle and the actuated structure that catches it.

\textit{Moving targets and catching:} Rodriguez-Ramos et al.\ landed a UAV on a moving platform with DRL \cite{rodriguez2018deep}. Zhang et al.\ train a mobile manipulator with a dexterous hand to catch objects in flight with RL and transfer the policy to hardware \cite{zhang2024catchit}. In both lines of work only one side of the meeting is controlled: the platform or the thrown object is passive.

\textit{Residual learning and demonstrations:} Residual policy learning adds a learned correction to a fixed controller \cite{silver2018residual,johannink2019residual}, and has recently been used with off-policy RL to fine-tune behavior-cloning policies on real dexterous hardware \cite{ankile2025residual}. Behavior cloning and demonstration-augmented policy gradients \cite{rajeswaran2018dapg} are the standard way to warm-start RL from a demonstrator. We compare both routes on the same controller.

\textit{Temporal abstraction and decision rate:} Repeating an action for several steps is a known and influential hyperparameter: TempoRL learns how long to repeat each action \cite{biedenkapp2021temporl}, and sequence RL lets a model-free policy act at a low decision frequency by emitting multi-step action sequences \cite{patel2024slow}. Formally, a held action is an option in a semi-MDP \cite{sutton1999options}. We use a fixed repeat on the residual only, and keep the potential-based shaping \cite{ng1999shaping} exact by discounting within the hold.

\section{Problem Formulation}
\label{sec:problem}

\begin{figure}[t]
\centering
\includegraphics[width=\columnwidth]{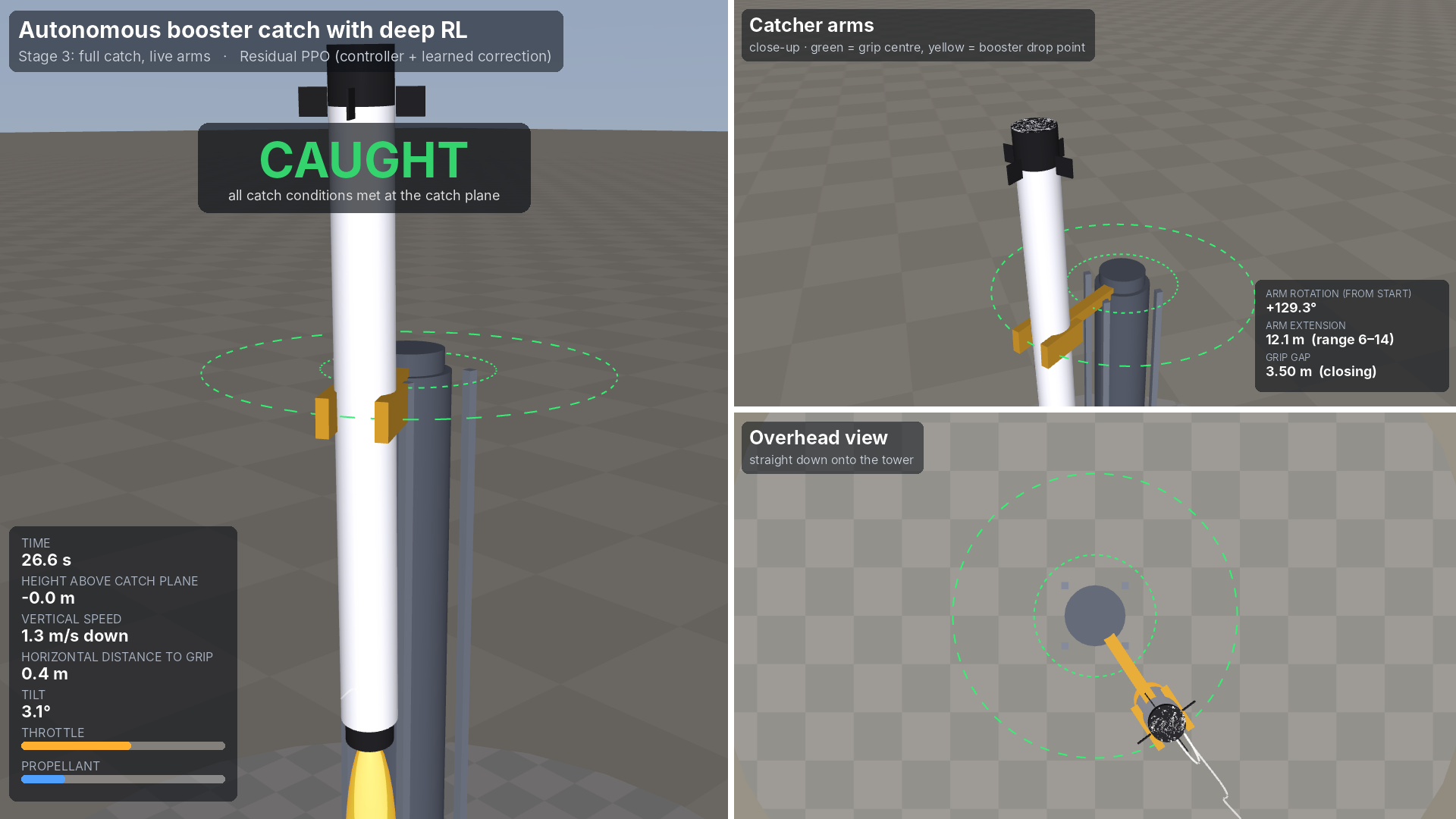}
\caption{A catch by the best residual PPO policy. Left: the booster at the catch instant. Top right: catcher arms, rotated $129^\circ$ from their start and extended to 12.1\,m. Bottom right: overhead view with the reachable annulus (dashed).}
\label{fig:frame}
\end{figure}

\subsection{Vehicle and catcher}
\label{sec:system}

The booster is a rigid body of mass 45,000\,kg, length 41.2\,m and diameter 3.66\,m, simulated in MuJoCo \cite{todorov2012mujoco} at 500\,Hz with control at 50\,Hz. Mass is held constant, and inertia uses a uniform-cylinder approximation. A single engine gives up to 845\,kN (thrust-to-weight 1.91) with a 40\% throttle floor and no shutdown, so the admissible thrust set is non-convex and the vehicle cannot hover without burning propellant. The nozzle gimbals up to $8^\circ$ (cone-clipped) at $30^\circ$/s, and a separate actuator gives $\pm5$\,kN\,m of roll torque. Axial and transverse drag act on the body with a center-of-pressure offset. Propellant flow is $\dot m = T/(I_{sp}g_0)$ with $I_{sp}=282$\,s, drawn from a 6000\,kg budget. All forces and torques are applied to MuJoCo as an external wrench in the world frame.

The catcher tower is fixed at the origin and cannot translate. Its arms rotate about the vertical axis at up to 0.35\,rad/s, with acceleration limit 0.5\,rad/s$^2$, and extend between 6 and 14\,m at up to 2\,m/s. The reachable catch points therefore form an annulus at the fixed catch altitude $z_c=50$\,m. The grip is not a policy action: it closes automatically when the booster is within 15\,m above the plane, 3\,m radially and $20^\circ$ in azimuth of the grip point. A policy that controls the grip directly can keep it closed for the whole episode and make the grip clause meaningless.

\subsection{Catch condition}

An episode ends when the booster crosses the catch plane (a catch attempt), hits the ground, leaves a 400\,m-radius, 600\,m-high region, exhausts propellant, or reaches 90\,s. A booster at 50\,m/s moves 1\,m per control step, so a pointwise altitude test would straddle the plane. We instead interpolate the state linearly to the crossing instant within the control step. At that instant, with velocities taken relative to the moving grip, the catch succeeds only if
\begin{equation}
\begin{aligned}
&|v_z^{\text{rel}}|\le 2\,\text{m/s},\quad \|v_{xy}^{\text{rel}}\|\le 1\,\text{m/s},\quad |e_r|\le 1\,\text{m},\\
&|e_\theta|\le 5^\circ,\quad \phi_{\text{tilt}}\le 5^\circ,\quad \|\omega\|\le 5^\circ/\text{s},\quad \text{grip closed},
\end{aligned}
\label{eq:catch}
\end{equation}
where $e_r$ and $e_\theta$ are the radial and azimuth errors to the grip point. On the full task the booster starts 250--350\,m up, 20--60\,m from the tower at any azimuth, descending at 25--45\,m/s with up to 10\,m/s lateral speed, $10^\circ$ tilt and $5^\circ$/s body rate, and the arms start at a random yaw.

\subsection{Markov decision process}

We model the task as an episodic MDP $(\mathcal{S},\mathcal{A},P,r,\rho_0,\gamma)$. The state is the full simulator state. The transition $P$ is deterministic; the only randomness is the initial-state distribution $\rho_0$. The policy receives a 36-dimensional observation $o_t=f(s_t)$ in four blocks:
\begin{itemize}
\item \emph{Rocket} (13): world velocity, the gravity direction in the body frame (instead of Euler angles, to avoid wrap-around and gimbal lock), body rates, actual gimbal deflection, and the propellant and time fractions.
\item \emph{Catcher} (6): arm yaw as $(\sin,\cos)$, yaw rate, normalized extension, extension rate and grip opening.
\item \emph{Relative} (11): radial, azimuthal and height errors to the grip point, relative velocity in cylindrical coordinates, lateral speed, distance, the excess over a feasible descent-speed envelope, and the ratio of arm slew time to time-to-plane.
\item \emph{Heading} (6): the vector to the grip point and the relative velocity in the body frame. Without this block the booster's roll about its long axis is unobservable, and the same gimbal command pushes it in different world directions.
\end{itemize}
The action $a_t\in[-1,1]^6$ maps to throttle, two gimbal commands, roll torque, arm yaw rate and arm extension rate. The throttle map is centered on hover, so $a_0=0$ holds altitude.

\subsection{Reward}

The per-step reward is
\begin{equation}
r_t = \sum_k w_k\big(\gamma\,\Phi_k(s_{t+1}) - \Phi_k(s_t)\big) - c^\top u_t + R_{\text{term}},
\label{eq:reward}
\end{equation}
a potential-based shaping term \cite{ng1999shaping}, per-step costs $c^\top u_t$, and a terminal reward. Each potential is bounded, $\Phi_k=-x_k/(x_k+\sigma_k)\in(-1,0]$, so its gradient is steepest near the goal and its magnitude does not depend on how far away an episode starts. The terms cover 3-D distance to the grip, proximity-gated relative speed, tilt, body rate, proximity-gated arm--booster azimuth alignment, horizontal miss distance, and the excess descent speed over the envelope
\begin{equation}
v_{\lim}(h)=\min\!\big(v_{\max},\sqrt{v_{td}^2+2a\,h}\big),
\label{eq:envelope}
\end{equation}
with $a=4$\,m/s$^2$ and $v_{td}=1$\,m/s. Only descending faster than $v_{\lim}$ is penalized. The costs cover propellant flow, arm motion, gimbal deflection and elapsed time. The terminal reward is $+400$ for a catch, $-50$ for a miss, $-300$ for a crash, $-400$ for leaving the region, $-50$ for propellant exhaustion and $-100$ for a timeout. The environment's shaping discount must equal the agent's; otherwise the shaping no longer telescopes and pays the agent for bad states.

\subsection{Curriculum}

The full task is too hard to explore from scratch: until a first catch occurs, every plane crossing is a guaranteed penalty. We define four stages of the same descent task with increasing difficulty (\cref{tab:stages} in the Appendix). Stages 0--2 freeze the arms; stage~3 is the full task. During curriculum training, a progress variable $p\in[0,1]$ linearly blends every tolerance and initial-condition range toward the next stage, and advances by 0.1 when the recent success rate exceeds a threshold. All headline results are on stage~3.

\section{Method}
\label{sec:method}

\begin{figure}[t]
\centering
\resizebox{\columnwidth}{!}{\begin{tikzpicture}[
  font=\scriptsize, >={Stealth[length=1.6mm]},
  box/.style={draw, rounded corners=2pt, align=center, minimum height=7mm, inner sep=2pt, fill=#1},
  box/.default=white]
\node[box=blue!8, minimum width=2.6cm] (env) {MuJoCo environment\\booster + catcher arms\\(500\,Hz physics)};
\node[box=orange!12, right=0.9cm of env, minimum width=2.4cm] (obs) {Observation $o_t$ (36-D)\\rocket $|$ catcher $|$\\relative $|$ heading};
\node[box=green!10, below=0.55cm of obs, minimum width=2.4cm] (pol) {Residual policy $\pi_\theta$\\PPO, $256{\times}256$ MLP\\10\,Hz, held $k{=}5$ steps};
\node[box=gray!12, below=0.55cm of env, minimum width=2.6cm] (ctrl) {Cascaded controller $\pi_c$\\true state, 50\,Hz};
\node[draw, circle, inner sep=1pt, below=0.55cm of $(ctrl)!0.5!(pol)$] (sum) {$+$};
\node[box=white, below=0.45cm of sum, minimum width=5.6cm] (act) {$a_t=\mathrm{clip}(\pi_c+\beta\,\pi_\theta)$: throttle, gimbal (2), roll, arm yaw rate, arm extension rate};
\draw[->] (env) -- (obs);
\draw[->] (obs) -- (pol);
\draw[->] (env) -- node[left]{$s_t$} (ctrl);
\draw[->] (ctrl) |- (sum);
\draw[->] (pol) |- node[pos=0.25,right]{$\beta$} (sum);
\draw[->] (sum) -- (act);
\draw[->] (act.west) -- ++(-0.25,0) |- (env.west);
\end{tikzpicture}}
\caption{Overview of residual PPO at a reduced decision rate. The controller acts at every 50\,Hz step; the policy's correction is held for $k=5$ steps. The grip is scheduled from the approach geometry, the catch is checked at the interpolated plane crossing, and the reward \cref{eq:reward} is summed over each hold \cref{eq:repeat}.}
\label{fig:arch}
\end{figure}
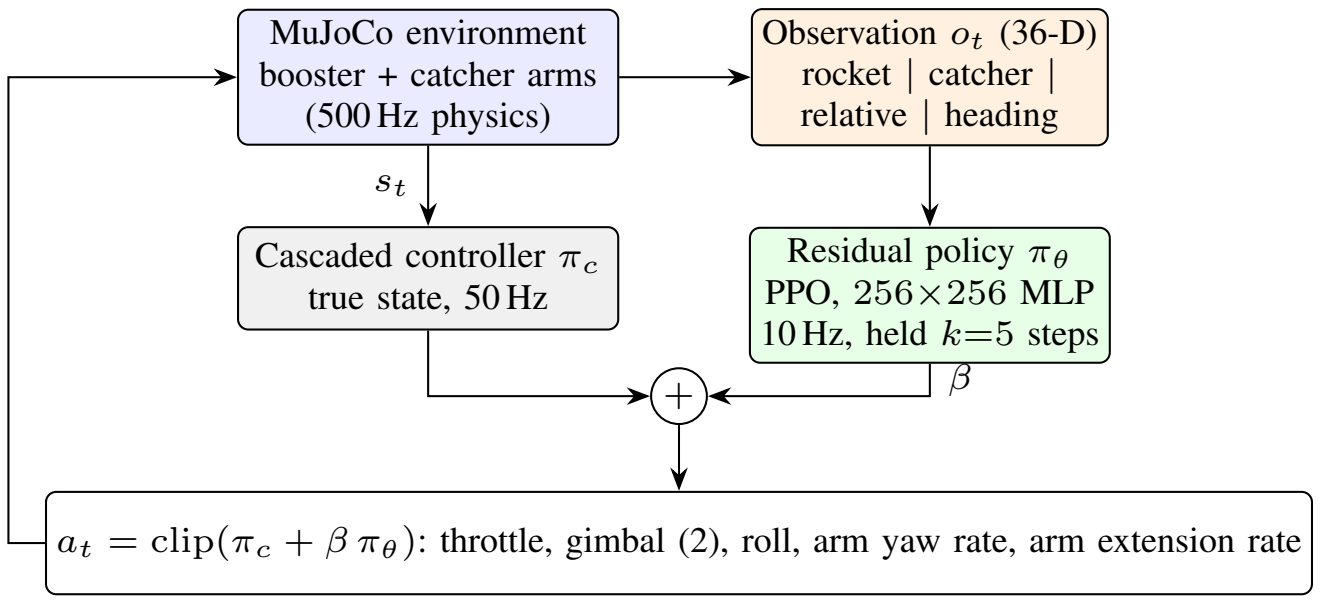

\Cref{fig:arch} shows the overall pipeline. A cascaded controller $\pi_c$ computes a nominal action from the true state at every 50\,Hz step. A neural policy $\pi_\theta$ observes $o_t$, outputs a correction at a lower rate, and is trained with PPO. The executed action is the clipped sum of the two. All learning is model-free: PPO learns the policy and a value function from simulated episodes and never learns or queries a dynamics model. The cascaded controller is the only component designed with knowledge of the physics. The rest of this section describes each component.

\subsection{Cascaded controller}

The controller $\pi_c$ serves as baseline, demonstrator and residual base. An outer loop computes a desired horizontal acceleration with a PD law on the offset to the grip point ($k_p=0.3$, $k_d=2.0$, capped at 1.2\,m/s$^2$), and a desired vertical acceleration that tracks a braking profile of the form of \cref{eq:envelope}. The desired thrust vector $m(a_x,a_y,a_z+g)$ is limited to $12^\circ$ of tilt; its direction is the attitude setpoint and its projection on the body axis sets the throttle. An inner loop maps the body-frame attitude error to the two gimbal channels with a second-order law ($\omega_n=2$\,rad/s, $\zeta=0.9$) and damps roll with the roll channel. With live arms, the controller also slews the arms toward the booster's azimuth, extends them toward its radius, and holds the descent back while the booster is still far from the grip point. The controller reads the true simulator state.

\subsection{Behavior cloning warm start}

As a warm-start baseline, we collect 2000 controller episodes with Gaussian action noise ($\sigma=0.1$) while recording the clean controller action, so that the data covers recovery from small errors. We regress the policy mean onto the controller actions and the value function onto discounted returns for 30 epochs, then run PPO. In a DAPG-style variant \cite{rajeswaran2018dapg} we keep a BC loss on the demonstration data during PPO, with a coefficient that decays linearly to zero.

\subsection{Residual policy}

In residual PPO the controller stays in the loop and the network learns a bounded correction \cite{silver2018residual,johannink2019residual}:
\begin{equation}
a_t=\operatorname{clip}\big(\pi_c(s_t)+\beta\,\pi_\theta(o_t),\,-1,\,1\big),
\label{eq:residual}
\end{equation}
with residual scale $\beta\in\{0.3,0.5,0.7\}$. The policy's output layer is initialized near zero, so training starts from the controller's own performance, and $\beta$ bounds how far PPO can move the executed action away from the controller.

\subsection{Reduced decision rate}

With action repeat $k$, the policy's correction is held for $k$ simulator steps while $\pi_c$ is still evaluated at every step. The rewards inside the hold are accumulated with the environment discount,
\begin{equation}
R_t=\sum_{i=0}^{k-1}\gamma^i r_{t+i},\qquad \gamma_{\text{agent}}=\gamma^k,
\label{eq:repeat}
\end{equation}
which is the semi-MDP form \cite{sutton1999options}. With this choice the shaping in \cref{eq:reward} still telescopes exactly over each hold. We use $k=5$, so the policy decides at 10\,Hz and a typical 28\,s descent takes about 280 decisions instead of 1400. Algorithm~1 summarizes one training iteration.

\begin{figure}[t]
\centering
\hrule\vspace{3pt}
\noindent\textbf{Algorithm 1:} Residual PPO at a reduced decision rate\vspace{2pt}
\hrule\vspace{3pt}
\begin{minipage}{0.97\columnwidth}\small
\textbf{Input:} controller $\pi_c$, residual scale $\beta$, repeat $k$, discount $\gamma$\\
\algline{1}{Initialize $\pi_\theta$ with near-zero output and value net $V_\psi$}
\algline{2}{\textbf{for} each PPO iteration \textbf{do}}
\algline{3}{\quad\textbf{for} each decision $j$ in the rollout \textbf{do}}
\algline{4}{\quad\quad $u_j\sim\pi_\theta(\cdot\mid o_j)$;\; $R_j\gets0$}
\algline{5}{\quad\quad\textbf{for} $i=0,\dots,k-1$ \textbf{do} \hfill (50\,Hz steps)}
\algline{6}{\quad\quad\quad $a\gets\operatorname{clip}(\pi_c(s)+\beta u_j,-1,1)$}
\algline{7}{\quad\quad\quad step the simulator with $a$; observe $r$, $s'$}
\algline{8}{\quad\quad\quad $R_j\gets R_j+\gamma^i r$; \textbf{break} if terminal}
\algline{9}{\quad Compute GAE advantages with $\gamma_{\text{agent}}=\gamma^k$}
\algline{10}{\quad Update $\theta,\psi$ with the PPO clipped objective}
\algline{11}{\quad Periodically evaluate on stage 3; keep the best policy}
\end{minipage}
\vspace{2pt}\hrule
\end{figure}

\subsection{Controller fade}
\label{sec:fade-method}

A residual policy could score well while contributing little. To measure how much of the control the learned part provides, we scale the controller by a weight $w\in[0,1]$:
\begin{equation}
a_t=\operatorname{clip}\big(w\,\pi_c(s_t)+s(w)\,\pi_\theta(o_t),\,-1,\,1\big),
\label{eq:fade}
\end{equation}
with $s(w)=\beta+(1-\beta)(1-w)$, so that at $w=0$ the policy acts alone with the full action range. Starting from the best residual policy at $w=1$, we lower $w$ by 0.05 each time the periodic evaluation reaches a threshold (60\% or 50\%), and otherwise continue training at the current $w$. We define the PPO share of the control effort as
\begin{equation}
\rho=\frac{\overline{|s(w)\,\pi_\theta|}}{\overline{|w\,\pi_c|}+\overline{|s(w)\,\pi_\theta|}},
\label{eq:share}
\end{equation}
averaged over action dimensions and time steps.

\section{Experimental Setup}
\label{sec:setup}

\textit{Implementation.} The environment uses MuJoCo \cite{todorov2012mujoco} behind a Gymnasium interface. PPO \cite{schulman2017ppo} with generalized advantage estimation comes from Stable-Baselines3 \cite{raffin2021sb3}, unmodified. The controller, curriculum, BC, residual, action-repeat and controller-fade components are our own. Training ran on a single workstation with an NVIDIA RTX 4000 Ada GPU at about 12,000 simulator steps per second with 24 parallel environments; a 3M-decision 10\,Hz run (15M simulator steps) therefore takes about 20 minutes.

\textit{Hyperparameters.} \Cref{tab:hyper} in the Appendix lists the PPO settings. Learning rate, discount, clip range, GAE $\lambda$, epochs, entropy coefficient and network size were set from common continuous-control values and not tuned. The initial action standard deviation matters: with $\sigma=1$ about a third of sampled actions saturate. Residual runs train directly on stage~3 for 3M decisions. BC runs and the from-scratch run use the blended curriculum from stage~2 to stage~3.

\textit{Methods compared.} We compare: (i) the cascaded controller alone; (ii) PPO from scratch at 10\,Hz; (iii) BC only; (iv) BC followed by PPO at 50\,Hz, with and without the decaying BC loss, a lower learning rate ($2\times10^{-5}$) and a higher discount (0.999); (v) residual PPO at 50\,Hz; and (vi) residual PPO at 10\,Hz with $\beta\in\{0.3,0.5,0.7\}$.

\textit{Evaluation protocol.} During training, the deterministic policy is evaluated periodically on stage~3 with fixed seeds, and the best checkpoint is kept. This is model selection on held-out episodes; it does not change the learner. Every number we report re-evaluates the selected policy on 1000 separate episodes, with start conditions from a fixed evaluation seed shared by all methods. We give 95\% Wilson score intervals \cite{wilson1927probable}. All experiments are noise-free: only the initial conditions are random.

\section{Results}
\label{sec:results}

\subsection{Frozen-arm task}

On stage~2, where the arms are frozen and the booster must fly a lateral transfer to a fixed grip point, the controller catches \pct{95.2} (95\% CI 93.7--96.4) and residual PPO at 50\,Hz with $\beta=0.3$ catches \pct{95.8} (94.4--96.9). BC followed by PPO reaches \pct{86.7} at its best checkpoint (300 episodes) and then degrades with further training. On this task the controller is already strong, and no learned method is clearly better.

\subsection{Full task}

\begin{table}[t]
\centering
\caption{Stage-3 catch rates over 1000 episodes. Seeds are training seeds.}
\label{tab:main}
\footnotesize\setlength{\tabcolsep}{4pt}
\begin{tabular}{lc}
\toprule
Method & Catch rate \% (95\% CI) \\
\midrule
Cascaded controller & 57.9 (54.8--60.9) \\
PPO from scratch, 10\,Hz & 0.0$^\dagger$ \\
BC only (no PPO updates) & 62.2 (59.2--65.2) \\
BC + PPO, 50\,Hz, best checkpoint & 63.2 (60.2--66.1) \\
Residual PPO, 50\,Hz, $\beta=0.3$ & 62.0 (59.0--65.0) \\
\midrule
Residual PPO, 10\,Hz, $\beta=0.3$, seed 0 & 69.7 (66.8--72.5) \\
\quad seeds 1 / 2 / 3 & 62.3 / 64.9 / 63.8 \\
\quad mean $\pm$ s.d.\ over 4 seeds & \textbf{65.2 $\pm$ 3.2} \\
Residual PPO, 10\,Hz, $\beta=0.5$, seed 0 & \textbf{72.5 (69.7--75.2)} \\
\quad seed 1 & 61.1 (58.0--64.1) \\
Residual PPO, 10\,Hz, $\beta=0.7$, seed 0 & 67.4 (64.4--70.2) \\
\bottomrule
\multicolumn{2}{p{0.92\columnwidth}}{\scriptsize $^\dagger$ 100-episode training evaluations; no catch at any evaluation over 10M decisions.}
\end{tabular}
\end{table}

\begin{figure*}[t]
\centering
\includegraphics[width=\textwidth]{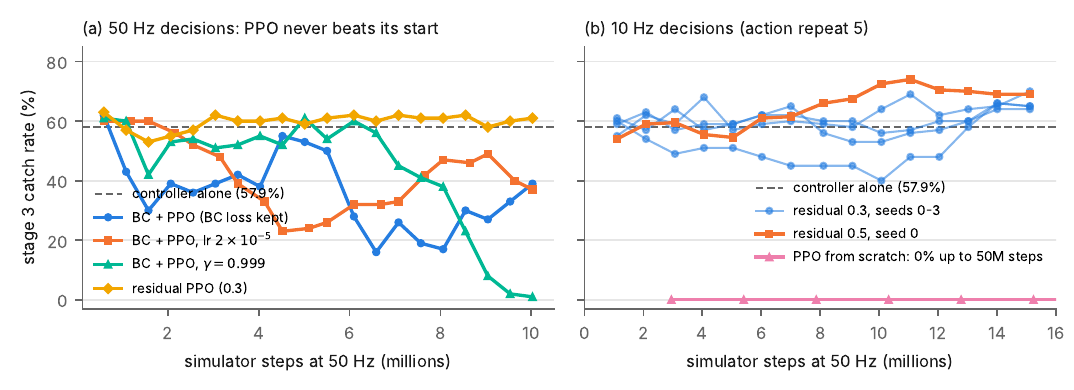}
\caption{Stage-3 catch rate during training (deterministic periodic evaluation, 100--200 episodes). (a) At 50\,Hz every warm-started variant starts near the controller and drifts down; a smaller learning rate or a larger discount only changes how it degrades, and residual PPO stays flat. (b) At 10\,Hz residual PPO improves in all four seeds with $\beta=0.3$, and to 74\% with $\beta=0.5$. PPO from scratch never catches. The x-axis counts 50\,Hz simulator steps, so both panels use the same amount of experience.}
\label{fig:curves}
\end{figure*}

\Cref{tab:main} and \cref{fig:curves} summarize stage~3.

\textit{PPO does not learn from scratch.} With no controller and no demonstrations, PPO at 10\,Hz never produces a catch over 10M decisions. Its curriculum does not advance past the first step, and 97\% of training episodes end in propellant exhaustion.

\textit{At 50\,Hz, PPO does not improve a warm start.} BC alone reaches \pct{62.2}, slightly above its own demonstrator, likely because the noisy demonstrations include recovery behavior. PPO updates on top of it never improve on this point. The best checkpoint of every 50\,Hz run is its first or second evaluation, and \cref{fig:curves}a shows the subsequent drift: to 16--55\% with the decaying BC loss, to 23\% with a five times smaller learning rate, and to 1\% with $\gamma=0.999$. Residual PPO at 50\,Hz is stable, because its correction is bounded, but flat: its evaluations stay between 53\% and 63\%.

\textit{At 10\,Hz, residual PPO improves.} The cleanest comparison is the same residual learner with $\beta=0.3$ and the same training seed at the two decision rates: \pct{62.0} at 50\,Hz and \pct{69.7} at 10\,Hz, with non-overlapping intervals. With $\beta=0.3$, all four seeds end above the controller, giving \pct{65.2}\,$\pm$\,3.2 (pooled 2617/4000, CI 63.9--66.9) against \pct{57.9}. Every seed's interval lies above the controller's point estimate. With $\beta=0.5$, the best single policy reaches \pct{72.5}, 14.6 points above the controller with non-overlapping intervals. The seed-to-seed spread is larger than the effect of $\beta$: the second $\beta=0.5$ seed reaches \pct{61.1}, and $\beta=0.7$ gives \pct{67.4}. A two-proportion $z$-test against the controller gives $z=6.85$ ($p<10^{-11}$) for the best policy and $z=4.43$ ($p<10^{-5}$) for the pooled four seeds, and each of the four $\beta=0.3$ seeds is individually significant at $p<0.05$. Because all methods are evaluated on the same start states, outcomes are positively correlated across methods, so this unpaired test is conservative. Training longer does not help. A 10M-decision run with $\beta=0.3$ peaked at 3.5M decisions and then declined; its best checkpoint scores \pct{69.2} on 1000 episodes, although its 100-episode training evaluation had read 79\%. Taking the maximum of many short evaluations overestimates the true rate, which is why we re-evaluate every selected policy on 1000 episodes.

\subsection{Value of a rotating catcher}
\label{sec:locked}

To test whether arm motion matters, we run the cascaded controller on the same 1000 stage-3 evaluation episodes with the arm yaw and extension rates held at zero, so the catch point stays where the arms start; the grip is still scheduled as usual. With moving arms the controller catches \pct{57.9}, and the arms rotate by a median of $98^\circ$ per episode. With locked arms it catches none of the 1000 episodes: \pct{45.3} run out of propellant trying to reach the fixed catch point, and the rest cross the plane outside the lateral-speed, azimuth or radial tolerance. Switching the controller to its frozen-arm (stage-2) guidance logic also gives no catches. A booster-only controller designed for this start distribution may do better, but under our controller the booster alone cannot reach a fixed catch point from starts at any azimuth 20--60\,m away within its propellant and tilt limits.

\subsection{How much does the residual control?}
\label{sec:fade}

\begin{figure*}[t]
\centering
\includegraphics[width=\textwidth]{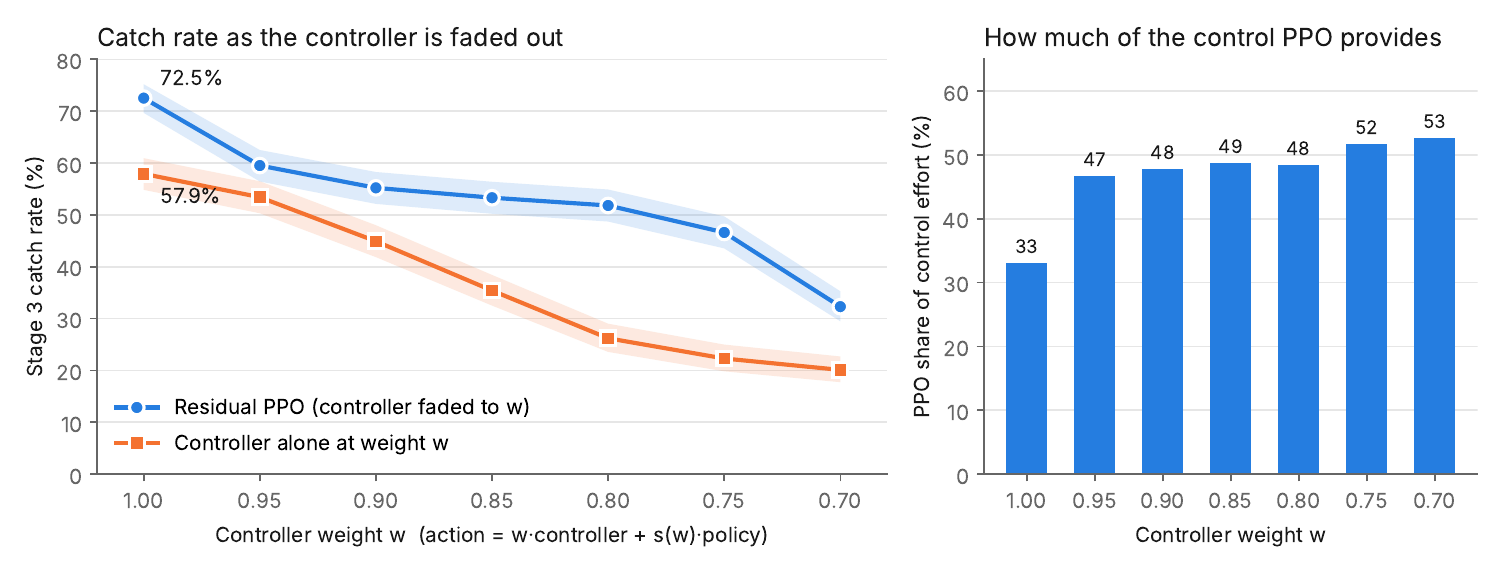}
\caption{Controller fade on stage 3 (1000 episodes per point, shaded 95\% CIs). Left: the residual policy trained at each controller weight $w$ (blue) against the controller alone at the same weight with the policy output set to zero (orange). Right: PPO's share of the control effort, \cref{eq:share}.}
\label{fig:fade}
\end{figure*}

\Cref{fig:fade} and \cref{tab:fade} (Appendix) show that the residual is not a small correction. In the best policy at $w=1$ it already supplies a third of the control effort. As the controller is faded, its share rises to about half, and the combined system keeps a weakened controller working far better than it works alone: at $w=0.8$ the controller alone catches \pct{26.2} and the combined system \pct{51.8}. The fade has a cost. Every faded policy is below the $w=1$ policy, the policy matches the full controller only down to about $w=0.95$, and below $w=0.75$ performance drops sharply. The learned policy cannot yet replace the controller, but it does a substantial part of the control.

\subsection{Learned behavior and failure modes}

\begin{figure}[t]
\centering
\includegraphics[width=0.95\columnwidth]{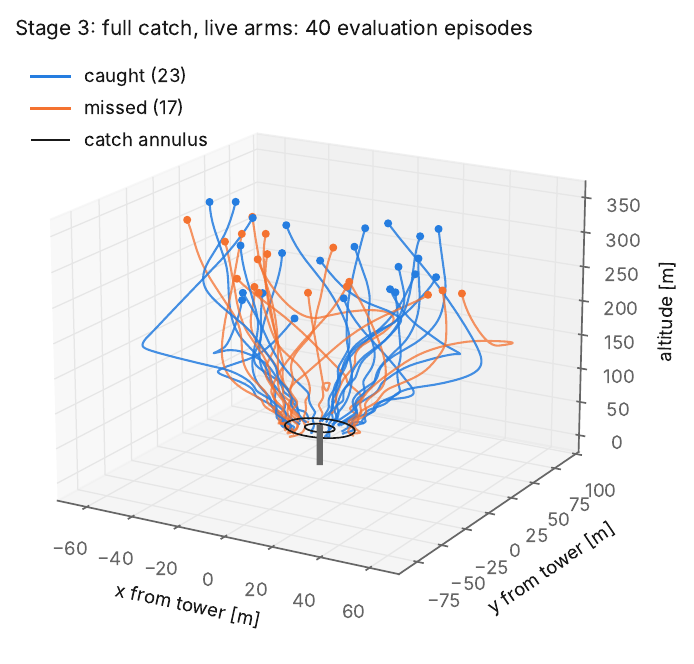}
\caption{Forty stage-3 evaluation trajectories of the best policy (23 catches). Starts cover all azimuths at 20--60\,m radius; the catch annulus is drawn at the catch plane.}
\label{fig:traj}
\end{figure}

\Cref{fig:traj} shows trajectories from all azimuths converging on the catch annulus, and \cref{fig:ts} (Appendix) shows a typical catch: a full-throttle brake, a long lateral translation at moderate throttle, and a final settle. The arms swing well over $90^\circ$ when the booster approaches from the far side ($129^\circ$ in \cref{fig:frame}).

The best policy fails mainly at the plane rather than before it. Over 1000 episodes, 21.6\% cross the plane and miss and 5.9\% run out of propellant; none crash or leave the region. Among the 941 plane crossings, the clauses that fail most often are radial error (20.5\%), grip not yet closed (8.4\%) and lateral speed (6.4\%); tilt and angular rate never fail. The median radial error at the plane is 0.37\,m but the 90th percentile is 2.3\,m, so misses come from a tail of approaches that arrive off target, not from a uniform lack of precision. The policy uses 4614\,kg of propellant on average, 77\% of the budget.

\section{Discussion}
\label{sec:discussion}

\textit{Why does PPO stall at 50\,Hz?} Our explanation is credit assignment. A stage-3 descent is about 1400 decisions at 50\,Hz. With $\gamma=0.995$ the effective horizon is about 200 steps (4\,s), and the catch reward seen from the start of the descent is discounted by $0.995^{1400}\approx10^{-3}$. Potential-based shaping does not change this: it leaves the optimal policy unchanged \cite{ng1999shaping}, and for the same reason it leaves the advantage of an early decision dependent on the same noisy terminal outcome. The gradient is then dominated by per-step costs and exploration noise, and PPO moves a precise starting policy away from where it was. Raising $\gamma$ extends the horizon but increases the variance of the return, a lower learning rate only slows the drift, and a BC anchor holds the policy only on demonstration states. Holding each correction for five steps cuts the number of decisions per episode by five without discounting the catch more heavily, and it makes the exploration noise of each decision act for 0.1\,s, long enough to change the trajectory. This is consistent with prior observations that action repetition is an important parameter in RL \cite{biedenkapp2021temporl,patel2024slow}. We have not yet separated the effect of the decision rate from that of the residual (see Limitations).

\textit{Residual learning as structure.} The controller provides what PPO could not find alone: a stable thrust schedule around hover and a reasonable approach geometry. The bounded residual keeps exploration near that working behavior. The fade results suggest the useful structure is concentrated in part of the controller: the learned policy can replace about a quarter of it before performance drops below the original controller.

\textit{Limitations.} All results are noise-free: there is no sensor noise, actuator noise, wind or parameter uncertainty. The catch is a set of kinematic conditions at the plane, not a contact simulation, and vehicle mass is constant. The \pct{72.5} policy is a single seed and $\beta=0.5$ has only two seeds; the stronger claim is the four-seed mean of \pct{65.2} at $\beta=0.3$. Each 50\,Hz variant is a single seed. We did not run BC + PPO at 10\,Hz without the residual, or other repeat lengths than $k=5$, so we cannot yet say whether the decision rate alone is sufficient. The from-scratch run used a larger rollout and a smaller initial action noise than the residual runs. The locked-arm comparison uses a controller designed for moving arms. The only non-learned baseline is our own controller, which uses the true state and whose gains were tuned in the same simulator; an optimization-based or model-predictive baseline \cite{szmuk2017successive} may narrow the gap.

\section{Conclusion}

We posed tower-based booster catching as a single control problem in which one policy flies the booster and drives the catcher arms, and built a MuJoCo benchmark for it. Standard PPO fails on this task: it never catches from scratch and does not improve any warm start at 50\,Hz. Residual PPO at a 10\,Hz decision rate does learn. It beats the cascaded controller by 7.3 points on average over four seeds and by 14.6 points for the best policy, and it supplies a third to a half of the control effort. Future work will add process and observation noise with domain randomization to study robustness, isolate the effect of the decision rate with a wider set of repeat lengths and algorithms such as SAC, model the catch with contact dynamics, and reduce the policy's reliance on the controller.

\section*{Acknowledgment}
An AI tool (Anthropic's Claude) was used to assist with writing and coding.

\bibliographystyle{IEEEtran}
\bibliography{2026-12-03-refs}

\appendix
\label{sec:appendix}

\subsection*{A. Curriculum stages}
\Cref{tab:stages} lists the tolerances and start conditions of each curriculum stage. Stages 0--2 freeze the arms at a fixed azimuth and mid-travel radius; stage~3 is the full task used for all headline results. During curriculum training a progress variable blends all numeric tolerances and start ranges linearly toward the target stage, while the arm and grip switches change as soon as progress is positive.

\begin{table}[h]
\centering
\caption{Curriculum stages: catch tolerances and start conditions.}
\label{tab:stages}
\footnotesize\setlength{\tabcolsep}{4pt}
\begin{tabular}{lcccc}
\toprule
 & Stage 0 & Stage 1 & Stage 2 & Stage 3 \\
\midrule
Vertical speed (m/s) & 10 & 4 & 3 & 2 \\
Lateral speed (m/s) & 8 & 3 & 2 & 1 \\
Radial error (m) & 8 & 4 & 2 & 1 \\
Azimuth error (deg) & 60 & 30 & 15 & 5 \\
Tilt (deg) & 30 & 15 & 10 & 5 \\
Angular rate (deg/s) & 40 & 15 & 10 & 5 \\
Grip closed & -- & -- & -- & yes \\
Arms & frozen & frozen & frozen & live \\
\midrule
Start altitude (m) & 100--130 & 130--170 & 220--300 & 250--350 \\
Start radius (m) & 8--12 & 7--13 & 5--20 & 20--60 \\
Descent speed (m/s) & 5--10 & 5--15 & 20--35 & 25--45 \\
\bottomrule
\end{tabular}
\end{table}

\subsection*{B. Training details}
\Cref{tab:hyper} lists the PPO settings. PPO is the Stable-Baselines3 implementation with advantage normalization, value-loss coefficient 0.5 and separate policy and value networks. Observations and rewards are normalized online, with reward clipping at 50. Each dense reward term is clipped to $\pm100$ before the terminal reward is added. The BC warm start fits the actor mean to 2000 noisy controller episodes for 30 epochs and fits the critic to discounted returns; the DAPG-style variant decays the BC coefficient linearly from 1 to 0. During training the best policy is selected by deterministic evaluation on stage~3 with seeds disjoint from the final 1000-episode evaluation.

\begin{table}[h]
\centering
\caption{PPO hyperparameters (10\,Hz residual runs; 50\,Hz runs differ as noted).}
\label{tab:hyper}
\footnotesize\setlength{\tabcolsep}{4pt}
\begin{tabular}{ll}
\toprule
Parallel environments & 24 \\
Rollout length per env & 1024 decisions (50\,Hz: 4096) \\
Minibatch size & 8192 (50\,Hz: 16384) \\
Epochs per update & 4 \\
Learning rate & $1\times10^{-4}$ \\
Discount $\gamma$ (per 50\,Hz step) & 0.995 \;($\gamma_{\text{agent}}=0.995^5$) \\
GAE $\lambda$ / clip range & 0.95 / 0.2 \\
Entropy coefficient & 0.002 \\
Initial $\log\sigma$ & $-1.1$ (BC and scratch runs: $-2.0$) \\
Networks & separate MLPs, $256\times256$ \\
Normalization & observations and rewards \\
Max gradient norm & 0.5 \\
Training length & 3M decisions (15M simulator steps) \\
Periodic evaluation & 200 episodes every 200k decisions \\
\bottomrule
\end{tabular}
\end{table}

\subsection*{C. Controller fade}
\Cref{tab:fade} gives the numbers behind \cref{fig:fade}. The controller-alone column evaluates $\pi_c$ scaled by $w$ with the policy output set to zero.

\begin{table}[h]
\centering
\caption{Controller fade: catch rate (\%) at controller weight $w$, 1000 episodes each.}
\label{tab:fade}
\footnotesize
\begin{tabular}{cccc}
\toprule
$w$ & Residual PPO & Controller alone & PPO share $\rho$ \\
\midrule
1.00 & 72.5 & 57.9 & 33\% \\
0.95 & 59.5 & 53.4 & 47\% \\
0.90 & 55.2 & 44.9 & 48\% \\
0.85 & 53.3 & 35.4 & 49\% \\
0.80 & 51.8 & 26.2 & 48\% \\
0.75 & 46.6 & 22.3 & 52\% \\
0.70 & 32.3 & 20.1 & 53\% \\
\bottomrule
\end{tabular}
\end{table}

\subsection*{D. Example catch}
\begin{figure}[h]
\centering
\includegraphics[width=0.95\columnwidth]{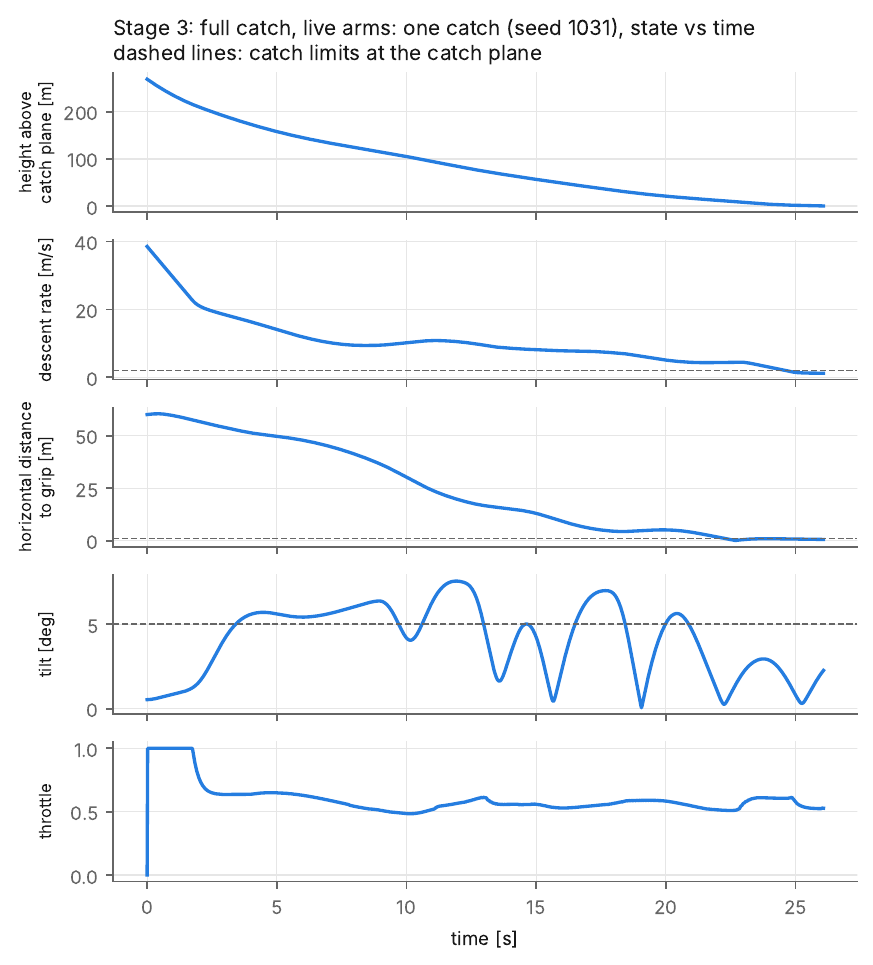}
\caption{State histories of one catch. The booster brakes at full throttle, descends at moderate throttle while closing 60\,m of horizontal distance, holds tilt mostly within $5$--$8^\circ$, and settles at the plane.}
\label{fig:ts}
\end{figure}

\Cref{fig:ts} shows the state histories of one catch by the best policy.

\end{document}